\documentclass[conf]{new-aiaa}
\usepackage[utf8]{inputenc}

\usepackage{graphicx}
\usepackage{amsmath}
\usepackage[version=4]{mhchem}
\usepackage{longtable,tabularx}
\usepackage{booktabs}
\usepackage{siunitx}
\DeclareSIUnit\gee{\ensuremath{g}}   

\title{Learning to imagine the engagement: a world model for planning asset defense under partial observability}

\author{Reza T. Batley, Darshan Sarojini and Sourav Saha}

\affil{Kevin T. Crofton Department of Aerospace and Ocean Engineering, Virginia Polytechnic Institute and State University, 1600 Innovation Drive, Blacksburg, VA 24060}

\begin{document}

\maketitle

\begin{abstract}
Defending ground assets against a raid hinges on when to commit limited resources and which threats to engage under imperfect information.
Not only do sensor measurements carry noise, but whether all threats have been detected is not known.
A competent planner must account for the possibility that future threats may appear.
This work introduces \textit{Athena}, a generative world model architecture.
Athena is adapted here to learn the evolution of multi-agent engagements from logged data.
It comprises two principal networks: the \textit{observer}, which maintains a predictive belief from noisy measurements, and the \textit{propagator}, which imagines joint continuations of the engagement conditioned upon the actions of the defender.
Athena affords the defender the ability to reason counterfactually about the engagement, i.e., exploring the possible consequences of decisions in imagination before committing to them in reality.
In synthetic two-dimensional engagements, planning in Athena's imagination reduces the mean number of high-value asset (HVA) hits by 49\%, whilst expending 16\% fewer interceptors than a tuned doctrine across 256 held-out engagements.
The cost metric accounts for hits on assets as well as interceptor expenditure. 
Compared to a reinforcement-learning policy trained in the true simulator, Athena incurs no higher engagement cost in 81\% of engagements, reducing HVA hits by 27\% whilst expending 4\% fewer interceptors.
\end{abstract}

\section{Nomenclature}

{\renewcommand\arraystretch{1.0}
\noindent\begin{longtable*}{@{}p{0.25\linewidth} @{\quad=\quad} p{0.68\linewidth}@{}}

\multicolumn{2}{@{}l}{\textit{Terminology}} \\[3pt]

World model
    & Learned generative model of the evolution of an environment \\
Partial observability
    & Incomplete knowledge of the underlying world state \\
Imagination
    & Generation of hypothetical continuations within a world model \\
Counterfactual
    & Hypothetical continuation conditioned upon an alternative decision \\
Rollout
    & Sampled sequence of successive states and actions \\
Bayesian belief
    & Conditional probability distribution over the world state given the observed history \\
Predictive belief
    & Learned representation of the observed history intended to retain information relevant to prediction \\
Observer
    & Network maintaining the predictive belief from observations and actions \\
Predictor
    & Network decoding the predictive belief at requested temporal horizons \\
Propagator
    & Generative network sampling joint agent states and activity \\
Generative anchor
    & Reference state about which a stochastic correction is generated \\
Kinematic anchor
    & Generative anchor constructed from elementary kinematics \\
Belief slot
    & Component of the predictive belief associated with an agent, provisional agent or register \\
Existence
    & Discrete indication of whether an agent is active in a frame \\
Scenario prior
    & Distribution governing the initial engagement configuration and future arrivals \\
Proposal policy
    & Policy supplying candidate decisions for search \\
Continuation policy
    & Policy governing subsequent actions within sampled futures \\
Commitment horizon
    & Number of engagement steps for which a candidate decision is held \\
Evader
    & Incoming threat \\
Interceptor
    & Defensive agent launched to intercept an evader \\
Capture
    & Successful interception of an evader \\
Leak
    & Evader reaching the ground without being captured \\
Asset hit
    & Leak occurring within the boundaries of a valued asset \\
Follow-on arrival
    & Appearance of an additional evader during an engagement \\
Asset map
    & Spatial distribution of ground asset valuations \\
Commander's intent
    & Valuation of assets and price of interceptor launches \\
Privileged information
    & Knowledge unavailable to the defender through its ordinary observations \\
[6pt]
\multicolumn{2}{@{}l}{\textit{Reference methods}} \\[3pt]

Classical state estimator
    & Estimator constructed from prescribed dynamics and observation laws \\
Constant-velocity reference
    & Gaussian state estimator assuming constant-velocity evader motion \\
Bayesian arrival model
    & Probabilistic model of undetected evaders constructed from the scenario prior \\
Kalman
    & Reference combining Kalman filtering and the Bayesian arrival model \\
Importance Filter
    & Physics- and event-aware estimator using importance sampling and joint replay \\
Physics Search
    & Planner using the Importance Filter and known simulator dynamics in place of Athena \\
TTI
    & Time-to-intercept rule-based controller \\
Doctrine
    & Tuned asset-aware rule-based controller \\
PPO
    & Assignment-only controller trained by proximal policy optimization in the simulator \\
PPO + Offsets
    & Simulator-trained reinforcement-learning controller additionally learning guidance offsets \\
Perfect Tracks
    & Physics Search reference supplied with the exact states of detected evaders \\
Oracle
    & Finite-search reference planner supplied with the complete world state, including future arrivals \\
[6pt]
\multicolumn{2}{@{}l}{\textit{Evaluation measures}} \\[3pt]

Physical fidelity
    & Agreement between generated and realized physical states \\
Calibration
    & Statistical agreement between predicted probabilities and observed frequencies \\
CRPS
    & Continuous ranked probability score measuring the accuracy of continuous predictive distributions \\
RPS
    & Ranked probability score measuring the accuracy of discrete predictive distributions \\
Coverage
    & Empirical frequency with which realized values fall within predicted probability intervals \\
Undercoverage
    & Empirical coverage below the nominal probability \\
Engagement score
    & Negative sum of asset damage and interceptor launch costs \\
Engagement cost
    & Negative of the engagement score \\
Asset damage cost
    & Sum of asset valuations at realized ground impacts \\
Launch price
    & Cost of launching one interceptor \\
Paired comparison
    & Comparison of controllers evaluated on common engagement seeds \\
[6pt]
\multicolumn{2}{@{}l}{\textit{Principal symbols}} \\[3pt]

$a_t$                & Defender action at time $t$ \\
$b_t$                & Learned predictive belief \\
$b_t^\star$          & Bayesian belief \\
$b_t^{\mathrm{IF}}$  & Belief constructed by the Importance Filter \\
$h_t$                & History of observations and actions \\
$o_t$                & Observation at time $t$ \\
$x_t$                & World state at time $t$ \\
$\hat{x}_t$          & Sampled world state \\
$\mathcal{X}$        & World state space \\
$P_\mathcal{X}$      & World transition law \\
$P_\mathcal{O}$      & Observation law \\
$\mathcal{B}_\psi$   & Observer network \\
$\hat{P}_\theta$     & Generative transition model \\
$\pi$                & Defender policy \\
$J$                  & Engagement score \\
$\mathscr{V}$        & Asset valuation function \\
$t$                  & Engagement time \\
$T$                  & Engagement termination time \\
$\Delta t$           & Engagement time step \\
$k$                  & Prediction horizon \\
$H$                  & Decision commitment horizon \\
$C$                  & Number of candidate decisions per search round \\
$K$                  & Number of sampled continuations within an ensemble \\
$N_t(k)$             & Number of arrivals between $t$ and $t+k$ \\
$p_d$                & Detection dropout probability \\
$p_k$                & Capture probability \\
$\tau$               & Flow pseudo-time \\
$N_\tau$             & Number of flow integration steps \\
$z_\tau$             & Flow state at pseudo-time $\tau$ \\
$v_\theta$           & Learned probability transport velocity field \\
$\psi$               & Observer parameters \\
$\theta$             & Propagator parameters \\
$P_\pi$                    & Joint continuation distribution under policy $\pi$ \\
$\hat P_{\theta,\pi}$      & Learned joint continuation distribution \\
$\hat Q^\pi$               & Estimated expected score of a candidate decision \\
$c_{\mathrm{launch}}$      & Price of an individual interceptor launch \\
$N_{\mathrm{launch}}$      & Number of interceptors launched \\
$\mathscr L_{t:T}$         & Score accrued from time $t$ to termination \\
$p_t$                      & Agent position, km \\
$v_t$                      & Agent velocity, km/s \\
$\bar p_{t+k}$             & Generative position anchor, km \\
$\bar v_{t+k}$             & Generative velocity anchor, km/s \\
$c$                        & Conditioning information for the generative flow \\
$\Delta\tau$               & Flow integration step size \\
$\sigma$                   & Standard deviation of observation noise, km \\
$N_{\mathrm{joint}}$       & Number of joint worlds sampled by the Importance Filter \\
$\rho$                     & Raid configuration \\
$\Phi_t$                   & Simulator replay operator \\
$\varepsilon_{\mathrm{pos}}$  & Mean sampled position error, km \\
$\varepsilon_{\mathrm{CRPS}}$ & Continuous ranked probability score \\
$\varepsilon_{\mathrm{RPS}}$  & Ranked probability score

\end{longtable*}}

\section{Introduction}

Defending ground assets against a raid means irreversibly committing limited resources long before the outcome is known.
Via noisy sensor readings, a defender may see positions, but not velocities, and nothing at all of evaders yet to enter the battlefield.
Yet, both unseen evaders and the interactions between evaders and the defender's own interceptors determine most of the outcome of an engagement.
Good decision-making therefore rests on a model of the whole engagement: calibrated joint futures of every agent to the end of the engagement, given what the defender has seen, and what it chooses to do.

\begin{figure}[t]
    \centering
    \includegraphics[width=\linewidth]{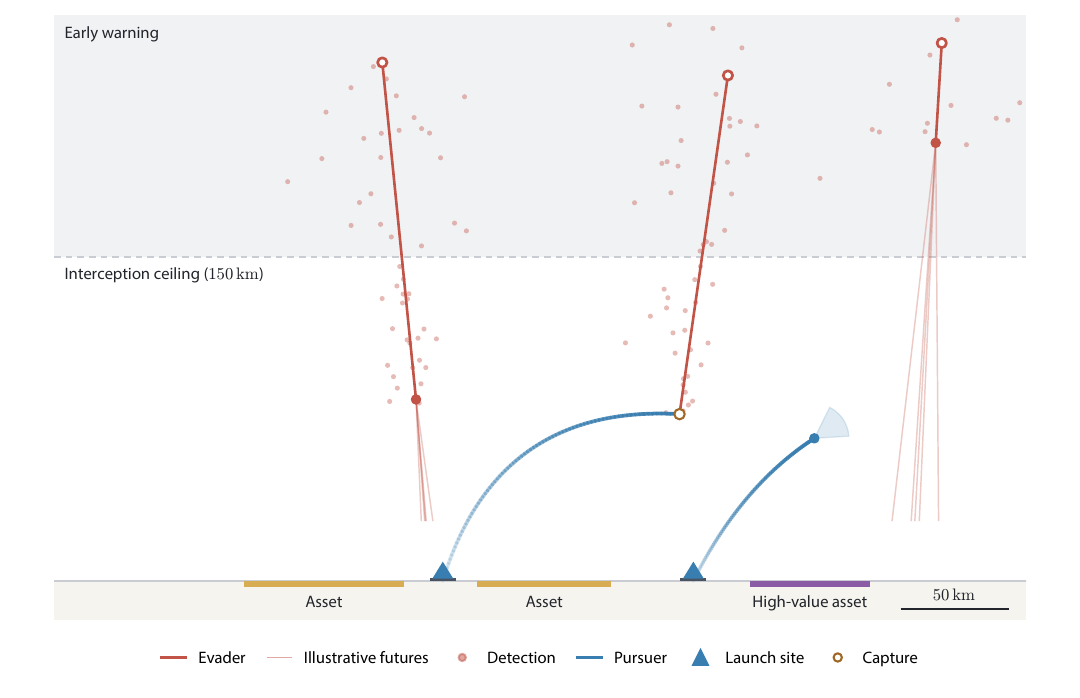}
    \caption{The problem setup. Evaders (red) appear above the ceiling, where they are observed more noisily but cannot be captured, and fly straight to the ground unless an interceptor (blue) captures them. 
    The defender sees only noisy evader positions (dots) and nothing of evaders yet to appear. 
    A leak costs the value of the ground it hits, most at the high-value asset.}
    \label{fig:setup}
\end{figure}

Figure \ref{fig:setup} illustrates the engagement.
Evaders enter above an interception ceiling, where they are observed more noisily but cannot be captured, and descend toward the ground unless intercepted by an interceptor launched from a ground site.
Each evader that reaches the ground incurs a cost determined by where it lands, with the greatest loss at the high-value asset.
The defender must allocate its limited interceptors among detected threats without knowing their exact trajectories or how many more evaders may appear.
An interception that seems worthwhile now may leave the high-value asset undefended later.

Existing approaches address different aspects of this problem: classical state estimation reconstructs the present state under prescribed dynamics, doctrine encodes rules for defensive decisions, and model-free reinforcement learning learns a policy through experience.
Planning under partial observability requires both a representation of what is currently unknown and a model of how the world evolves under subsequent actions.
Where the governing dynamics and observation laws are known, these can be constructed explicitly.
The question considered here is whether the information needed for planning can instead be learned from logged engagements.
A \textit{world model} provides this capability by maintaining a predictive representation of the observed history and generating possible continuations under proposed actions.
World models can sample joint futures of an entire engagement, including evaders not yet observed -- which must be sampled from the learned distribution -- and the consequences of the choices of the defender.
Since a world model predicts what happens rather than what it costs, the same generated engagement can be evaluated under different objectives -- it never receives the asset map or its valuation, allowing these to be changed without retraining.

\begin{figure}
    \centering
    \includegraphics[width=\linewidth]{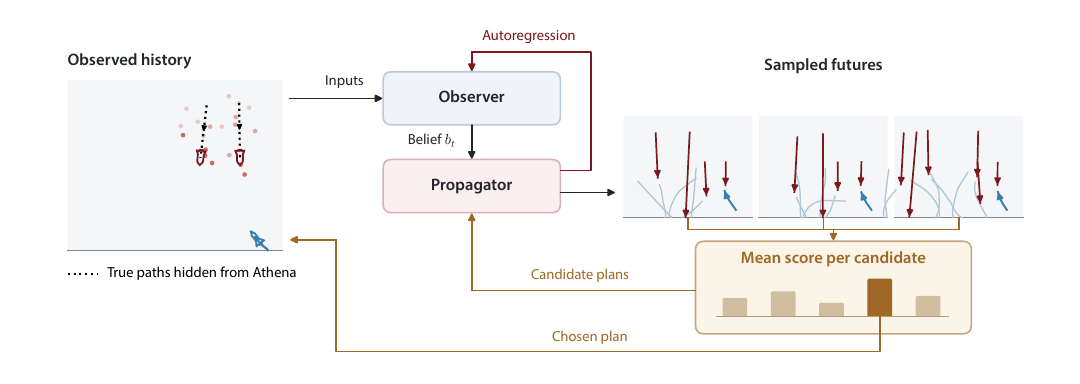}
    \caption{Planning within Athena.
    The observer encodes measurements into a predictive belief, from which the propagator samples joint continuations of the engagement conditioned upon the defender's actions.
    The outcomes of these continuations are evaluated against the commander's intent.}
    \label{fig:overview}
\end{figure}

This work introduces \textit{Athena}, a generative world model of multi-agent engagements learned from logged data.
Athena pairs an \textit{observer} with a \textit{propagator}.
The observer reads noisy measurements frame-by-frame into a recurrent belief about the engagement, with capacity for evaders that are yet to appear.
From that belief, the propagator samples a complete state of every agent both now and at the next frame: velocities that were never measured, which agents are active and evaders that newly appear.
Generated frames are then read back by the observer -- as observed ones -- so Athena samples complete engagements to their end, autoregressively, conditioned upon the actions of the defender.
Athena also incorporates built-in physics, a kinematic prior in that each agent's next state is generated as a correction to moving at its current velocity.
Agent states, activity and arrival counts are supervised during training, whilst captures and leaks are recovered from the generated trajectories rather than predicted as explicit event labels.
Figure \ref{fig:overview} illustrates how Athena is used for counterfactual reasoning at decision time.
Candidate decisions are evaluated through multiple sampled continuations of the engagement and compared according to their estimated expected scores.

Athena is evaluated both as a predictive model and as a tool for planning.
Its predictions of physical states and follow-on arrivals are compared against a weighted constant-velocity Gaussian estimator and a Bayesian arrival model, respectively.
For planning, Athena is compared against i) a tuned, handwritten doctrine, ii) reinforcement-learning policies trained within the true simulator, iii) planning with the true dynamics under the same partial information, and iv) a perfect-information oracle.
Across 256 held-out engagements, planning within Athena's imagination reduces mean engagement cost by 35.2\% relative to the tuned doctrine and by 23.5\% relative to PPO + Offsets.
Relative to these controllers, high-value asset hits are reduced by 49\% and 27\%, respectively, whilst interceptor expenditure is reduced by 16\% and 4\%.
On a common subset of 128 engagements, no statistically significant difference is observed between Athena and Physics Search.
Providing the latter with the exact states of detected evaders yields a greater observed improvement, indicating the importance of state uncertainty in the setting considered.

The contributions of this work are threefold.
First, a novel generative world model architecture is introduced, combining a data-assimilating observer with a physics-informed generative propagator to represent the joint evolution of agents whose states and existence are uncertain.
Second, a framework for counterfactual reasoning and planning within the learned world model is developed, separating the prediction of physical outcomes from the objectives against which they are evaluated.
Third, it is shown that a world model learned from logged engagements can support planning that outperforms conventional doctrine and reinforcement learning, whilst achieving comparable performance to a reference planner afforded explicit knowledge of the governing dynamics.

\section{Related work}
\label{sec:literature}

\subsection{Sequential decision-making under partial observability}

The allocation of limited defensive resources has traditionally been studied within the weapon--target assignment (WTA) literature.
Static formulations consider the allocation problem at a given instant, whilst dynamic formulations account for its evolution over successive decisions \cite{Kline2019,Li2024}.
These formulations provide the decision-making context in this study.

Under partial observability, decisions are made not upon the state of the world, but upon a belief about it.
The partially observable Markov decision process (POMDP) provides a formal treatment of this distinction \cite{Kaelbling1998}, with sampling-based methods such as partially observable Monte Carlo planning (POMCP) enabling planning through simulated continuations of the world \cite{Silver2010}.
Classical state estimation constructs beliefs from prescribed transition and observation models, through methods such as Kalman filtering \cite{Kalman1960} and particle filtering \cite{Gordon1993}.
Random finite set methods extend this treatment to populations whose cardinality is itself uncertain, accounting for the appearance and disappearance of agents \cite{Mahler2003}.

An alternative to explicitly reconstructing a posterior over the world state is to represent the information in the observation history through its predictive consequences.
This is the premise of predictive state representations \cite{Littman2001}, and motivates the learned predictive belief adopted in this work.

\subsection{Model-free reinforcement learning}

Model-free reinforcement learning learns a policy or value function through interaction with an environment, without explicitly learning its governing dynamics.
Policy gradient methods, such as proximal policy optimization (PPO) \cite{Schulman2017}, optimize a policy against the accumulated rewards of its actions.
Reinforcement learning has also been applied to weapon--target assignment and guidance problems \cite{Merkulov2024}.

Such policies can account for the long-term consequences of decisions through their training and can act without explicit search at inference.
However, the learned policy does not itself provide a generative representation of the environment through which alternative courses of action can be examined.

\subsection{World models and model-based learning}

The use of learned models for planning and policy improvement dates at least to Sutton's Dyna architecture \cite{Sutton1991}, which integrates learning from experience with learning from simulated transitions.
Ha and Schmidhuber \cite{Ha2018} subsequently demonstrated that a policy could be trained within a generative recurrent model of its environment and transferred back to the environment itself.

PlaNet \cite{Hafner2018} learns stochastic latent dynamics from observations and plans within the learned latent space at decision time.
Dreamer \cite{Hafner2019} instead learns behavior through imagined trajectories, allowing its policy to act without an explicit search at inference.
Both use learned representations of the environment to predict future evolution under the agent's actions.
This simulated trajectories are called imagined rollouts.

This work adopts the distinction between the model of the environment and the policy acting within it, but generates futures in physical state space.
The model is trained on logged states, observations and actions, independently of the objective against which its generated trajectories are subsequently evaluated.

\subsection{Multi-agent generative models}

Representing the world as a collection of interacting entities has been explored through graph-based physical simulators \cite{SanchezGonzalez2020} and object-centric generative world models \cite{Lin2020}.
The latter consider both the temporal evolution of individual objects and uncertainty in their joint evolution.

Related developments in autonomous driving have considered the joint prediction of interacting agents.
Scene Transformer \cite{Ngiam2021} treats motion prediction as a scene-level problem, whilst MotionLM \cite{Seff2023} generates joint futures through autoregressive sampling of motion tokens.
TrafficBots \cite{Zhang2023} considers learned multi-agent simulation in the context of downstream planning.

Athena considers a related problem in which the states of observed agents are only partially known, the population of agents changes over time, and the future evolution of the system depends upon the actions of the defender.
It combines a predictive belief with a conditional generative model of continuous agent states and discrete existence.

\begin{table}[t]
\centering
\caption{Engagement parameters.}
\label{tab:params}
\begin{tabular}{llr}
\toprule
& Parameter & Value \\
\midrule
Arena & Width $\times$ ceiling height & \qtyproduct{450 x 150}{\km} \\
& Time step & \qty{1}{\s} \\
& Longest engagement & \qty{171}{\s} \\
\midrule
Evaders & Number & \numrange{0}{12} \\
& Appearance before crossing the ceiling & \qty{30}{\s} \\
& Vertical velocity & \qtyrange{-3.5}{-2.5}{\km\per\s} \\
& Horizontal velocity & \qtyrange{-0.5}{0.5}{\km\per\s} \\
& Crossing point & uniform on \qtyrange{22.5}{427.5}{\km} \\
\midrule
Interceptors & Number & \numrange{4}{12} \\
& Boost: acceleration, duration & \qty{30}{\gee}, \qty{40}{\s} \\
& Coast: lateral acceleration, duration & \qty{10}{\gee}, \qty{15}{\s} \\
& Speed limit & \qty{2.7}{\km\per\s} \\
& Turn-rate limit & \qty{0.45}{\radian\per\s} \\
& Launches per site per step & 1 \\
\midrule
Capture & Range & \qty{16}{\km} \\
& Half-angle about the interceptor's heading & \ang{30} \\
\midrule
Observation & Detection noise $\sigma$, in the arena & \qty{6}{\km} \\
& Detection noise $\sigma$, above the ceiling & \qty{25}{\km} \\
& Detection dropout probability & \num{0.05} \\
\midrule
Raid prior & No raid & \qty{2}{\percent} \\
& Otherwise, waves (probability 2/3) & \numrange{1}{4} waves of \numrange{2}{5}, $\geq$\qty{12}{\s} apart \\
& Otherwise, ripple (probability 1/3) & \numrange{4}{12}, uniform on \qtyrange{0}{80}{\s} \\
\midrule
Objective & Leak value: HVA / city / empty ground & 50 / 5 / 0 \\
& Launch price & 1 \\
\midrule
Data & Train / validation / test engagements & \num{500000} / \num{50000} / \num{50000} \\
\bottomrule
\end{tabular}
\end{table}

\section{Problem formulation}
\label{sec:problem}

\subsection{Engagement}

A two-dimensional engagement, as illustrated in Figure \ref{fig:setup}, is considered; Table \ref{tab:params} lists its parameters.
The battlespace is \qty{450}{\km} wide with an interception ceiling of \qty{150}{\km}.
Above the ceiling is an early-warning band, where evaders are observed with more noise but cannot be captured.
Each engagement contains up to 12 evaders and \numrange{4}{12} interceptors, distributed among ground launch sites.

\paragraph{Evaders}

Evaders travel ballistically at constant velocity, neither manoeuvring nor reacting to the defender.
Each appears in the early-warning band \qty{30}{\s} before crossing the ceiling, and continues towards the ground unless captured.
An evader reaching the ground without being captured constitutes a leak.
A leak occurring within the boundaries of a valued asset constitutes an asset hit.

\paragraph{Interceptors}

Interceptors begin in inventory at their assigned launch sites.
A launch is irreversible, and each site can launch at most one interceptor per step.
Once launched, each interceptor begins with a small velocity and is controlled by a turn command rotating its heading at a rate bounded by \qty{0.45}{\radian\per\s}.
For the first \qty{40}{\s}, it accelerates at \qty{30}{\gee} along its heading, up to a speed of \qty{2.7}{\km\per\s}.
This is followed by \qty{15}{\s} of coasting at constant speed, with up to \qty{10}{\gee} of turning acceleration.
An interceptor ends when it captures an evader, reaches \qty{55}{\s} of flight, descends below \qty{2}{\km} after its first \qty{5}{\s} of flight, or leaves through a side or top boundary.

\paragraph{Captures}

An interceptor--evader pair qualifies for capture when the evader is i) inside the battlespace, ii) within \qty{16}{\km} of the interceptor, and iii) within \ang{30} of its heading.
These conditions are checked at three points in each step: the pair's closest approach, the step's midpoint, and its end.
Qualifying pairs are resolved one-to-one, nearest first, and each is a capture: both agents end.
In the robustness study of Section \ref{sec:pk}, a qualifying pair is instead captured with probability $p_k$; on a miss, the interceptor is expended and the evader continues.

An engagement ends when no evaders remain active or have yet to appear, at most \qty{171}{\s} after engagement start.

\subsection{Observations and actions}

At every step, the defender observes its own interceptors exactly (position, velocity, phase and flight time), its launch sites and their remaining inventory, and its own commands.
Of the evaders, it observes only noisy positions: Gaussian noise with a standard deviation of \qty{6}{\km} inside the battlespace and \qty{25}{\km} in the early-warning band, each detection being dropped with probability \num{0.05}.
Detections are labeled by track, so there is no association problem.
Evader velocities are never measured, and evaders that have yet to appear are not observed at all.
The defender's action $a_t$ comprises, for each interceptor, whether to launch it and its turn command.

\subsection{Prediction task}
\label{sec:prediction}

The world state at time $t\in\mathbb{N}$ is denoted by $x_t\in\mathcal{X}$, comprising the true positions, velocities, and status (inactive, active, or ended) of every agent, the inventory at each launch site, and the raid yet to come: when and where each evader still to appear will do so.
The defender cannot access this state; it knows only its history of observations and actions,
\begin{align}
    h_t=\{\langle o_i \rangle_{i=0}^t,\langle a_i\rangle_{i=0}^{t-1}\}.
\end{align}
The prediction task is to approximate the joint distribution of the remainder of the engagement,
\begin{align}
    P_\pi(x_{t+1:T}\mid h_t),
\end{align}
where $T$ is the end of the engagement and $\pi$ is the defender's policy after time $t$.
The policy acts upon its subsequent observations, so future actions and states are coupled.
The distribution must be joint over every agent, since agents interact through captures; it must cover evaders yet to appear; it must extend to the end of the engagement, where its consequences are decided; and it must be calibrated, so that the probabilities it assigns can be acted upon.
Conditioning upon the defender's actions allows the prediction model to be queried under different policies.
Discrete events (captures and leaks) are neither inputs nor training targets.
Their occurrence in generated engagements is inferred from agent motion and existence, whilst realized outcomes are determined by the simulator.

\subsection{Decision task}
\label{sec:decision}

Each engagement carries an asset map, known to the defender: one high-value asset (HVA), \qtyrange{30}{60}{\km} wide, and one or two cities, \qtyrange{45}{90}{\km} wide, on otherwise empty ground.
A leak costs the value of the ground where it lands, 50 at the HVA, 5 in a city, and 0 elsewhere, and each launch costs a price of 1.
The defender's engagement score is
\begin{align}
    J=-\left(\sum_{\text{leaks}}\mathscr V(\text{impact point})+c_{\mathrm{launch}}N_{\mathrm{launch}}\right),
\end{align}
where $\mathscr V$ is the asset valuation function, $c_{\mathrm{launch}}$ is the price of an individual launch, and $N_{\mathrm{launch}}$ is the total number of interceptors launched.
The engagement cost is defined as $-J$.
The asset valuations and launch price together constitute the commander's intent.
These enter the score and the controllers, but not Athena itself.
Except for the privileged-information references introduced in Section \ref{sec:baselines}, controllers act upon the defender's observed history $h_t$, the asset map and the commander's intent.

\subsection{Data}
\label{sec:data}

Athena learns from logged engagements, each run to completion in the simulator, recording the true state, the defender's observations and its actions at every step.
Engagements are drawn from a scenario prior.
With probability \num{0.02} there is no raid; otherwise the raid is either a sequence of waves (probability 2/3), with \numrange{1}{4} waves of \numrange{2}{5} evaders, each wave appearing at once, the first at the start and the rest within \qty{80}{\s} at least \qty{12}{\s} apart, or a ripple (probability 1/3) of \numrange{4}{12} evaders appearing independently and uniformly over the first \qty{80}{\s}.
Launch sites are either \numrange{1}{3} sites holding several interceptors each, or one site per interceptor, with equal probability, at random positions.
The defender is played by a mix of behavior policies, each acting in closed loop on its own tracker of the noisy observations: steering by time-to-intercept assignment, greedy pursuit, lead pursuit, or at random, and launching all interceptors at once, one or two per detected evader, holding a reserve, or at random.
This mixture of behavior policies exposes Athena to a diverse distribution of defender actions during training.
The data comprise \num{500000} training, \num{50000} validation, and \num{50000} test engagements from disjoint seed ranges; controllers are evaluated on the first 256 test engagements, each with a randomly drawn asset map.

\section{Method}
\label{sec:method}

\subsection{World state and belief}

Given the defender's action $a_t$, the engagement evolves according to a Markovian transition,
\begin{align}
    x_{t+1}\sim P_\mathcal{X}(\cdot\mid x_t,a_t),
\end{align}
and the defender receives an observation
\begin{align}
    o_t\sim P_\mathcal{O}(\cdot\mid x_t).
\end{align}
In the nominal setting, the transition is deterministic although uncertainty arises from the initial world state, including the raid and observations.
Athena learns from logged engagements without explicit access to the simulator's transition law.
The prescribed observation law is used separately to generate measurements for controllers acting within imagined engagements.
Only the Oracle of Section \ref{sec:oracle} has access to the complete world state $x_t$.

The defender's uncertainty about the world can be described by the ideal Bayesian belief
\begin{align}
    b_t^\star(dx)=P(x_t\in dx\mid h_t),
\end{align}
which includes uncertainty in the states of detected evaders and in the raid yet to come.
Computing it exactly requires knowing the transition and observation laws, and becomes difficult as agents appear, interact, and disappear.
Athena does not attempt to represent this posterior exactly, as it is generally intractable.
Rather, its Observer learns a finite-dimensional \textit{predictive belief},
\begin{align}
    b_t=\mathcal{B}_\psi(h_t),
\end{align}
intended to preserve the information in the history needed to approximately restore Markovianity: to predict what happens next.
Its purpose is to support the generation of plausible futures under the actions of the defender.

Athena approximates the prediction target of Section \ref{sec:prediction} by generating the engagement one frame at a time.
The propagator samples joint agent states conditioned upon the predictive belief and the defender's actions.
Generated frames are read back through the Observer, allowing generation to continue autoregressively.
Actions are supplied to the model as they are taken.

\subsection{Athena architecture}

\begin{figure}[h]
    \centering
    \includegraphics[width=\linewidth]{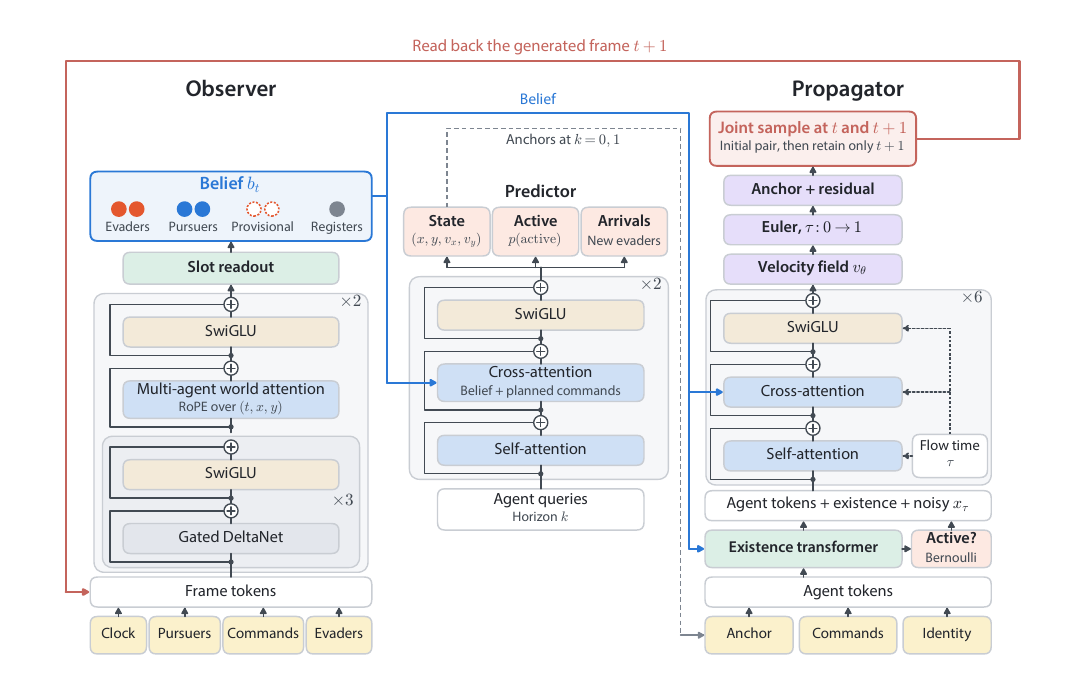}
    \caption{Neural architecture of Athena.
    The observer encodes the history of observations and actions into a predictive belief, which the predictor decodes at requested temporal horizons.
    The propagator generates joint agent states conditioned upon this belief, generative anchors and the defender's actions.
    Generated frames are read back by the observer for autoregressive generation.}
    \label{fig:athena}
\end{figure}

Figure \ref{fig:athena} illustrates the neural architecture of this world model.
At a high level, Athena consists of its observer, compressing the defender's observed history $h_t$ into a predictive belief, and its propagator, which samples the next joint state conditioned upon that belief and the defender's present actions.
A predictor reads out the belief at requested time horizons, providing anchors from which the propagator generates stochastic corrections.

\subsubsection{Tokens}

As in language models, tokens are the units through which Athena represents the engagement.
Athena expresses engagement information through a sequence of fixed-width vectors, each identifying what it represents and carrying the available measurements or commands.
At each frame, the observer receives a clock token, one token per interceptor containing its state, command, launch site, flight phase and time since launch, and one token per evader track containing its noisy detection or its absence.
Each evader tracked is assigned a random identity code, fixed within the engagement to allow the network to distinguish agents across frames without relying on their order in the sequence.
Each token also carries a spatiotemporal coordinate $p_i=(t_i,x_i,y_i)$, giving its time and position where known.
Tokens without a known position use zero spatial coordinates.

In this common representation, the observer can process measurements, missing detections and the defender's own actions through the same network.

\subsubsection{Observer}

The observer reads these tokens frame-by-frame, compressing the history into the predictive belief $b_t$.
It combines recurrent memory with multi-agent world attention, followed by a readout into agent-specific belief slots.

\paragraph{Recurrent memory}

Three of every four blocks use Gated DeltaNet \cite{Yang2024}, which processes tokens sequentially whilst updating a fixed-size recurrent state.
This recurrence, unlike standard attention, does not require storing every previously-seen token; its memory cost remains bounded as the engagement unfolds.
Information can pass between agents through the recurrence, whilst the fixed identity codes associate measurements belonging to the same agent across frames.
This is particularly important for estimating quantities that are never directly measured, such as evader velocity, and for retaining information through missed detections.

\paragraph{Multi-agent world attention}

Every fourth block instead uses \textit{multi-agent world attention} (MWA), through which tokens attend directly to agents in the current frame and the preceding 15 frames.
Interactions between agents strongly depend on their relative geometry: which evader is near which interceptor, and at what separation.
MWA therefore uses rotary positional embeddings (RoPE) \cite{Su2021} over time and space to encode relative displacement. 
For a token at spatiotemporal coordinate $\mathbf{c}_i=(t_i,x_i,y_i)$, RoPE rotates pairs of dimensions in its query and key vectors by angles proportional to their coordinates at a geometric ladder of frequencies.
Time is expressed in seconds and position in units of \qty{10}{\km} with frequencies $\omega_k=\pi 2^{-k}$ along each axis.
Writing $R(\mathbf{c}_i)$ as the resulting block-diagonal rotation, the attention score between tokens $i$ and $j$ becomes
\begin{align}
    \tilde q_i^T \tilde k_j
    &= (R(\mathbf{c}_i)q_i)^T R(\mathbf{c}_j)k_j\\
    &= q_i^T R(\mathbf{c}_j-\mathbf{c}_i)k_j.
\end{align}
The second equality follows since rotations are orthogonal and commute.
Thus, although each query and key is rotated using its own coordinates, their dot product depends on their relative displacement $p_j-p_i$.
The ladder of frequencies lets attention respond to separations at different spatial and temporal scales.
MWA thus provides direct, geometry-aware interactions between agents to complement the longer-term memory carried by the recurrence.

\paragraph{Belief readout}

Finally, learned slot queries read the observer's representation into the predictive belief $b_t$.
These comprise slots for tracked evaders and interceptors, provisional slots for evaders not yet observed, and register slots that can carry information not associated with any particular agent.
The provisional slots allow the observer to retain a representation of what may still appear.
The resulting belief is passed to the predictor and propagator, and used to generate the next joint state of the engagement.

\paragraph{Predictor}

To make the belief useful for prediction, the observer includes a predictor that decodes the state of each agent at a requested horizon $k$.
Positive horizons predict the future, $k=0$ estimates the present, and negative horizons recall the past.
The predictor is trained at
\begin{align}
    k\in\{-32,-8,0,1,4,16,48\},
\end{align}
with equal sampling weight across horizons.
The predictor uses one query per agent, containing its slot type, identity code and a Fourier embedding of $k$, alongside a query for the number of new evaders.
Its memory consists of the belief slots and a sequence of plan tokens, one for each future step.
Each plan token contains the launch and turn commands for every interceptor, together with the step time.
Steps beyond the requested horizon receive a learned beyond-horizon token; queries into the past do not receive a plan.
The predictor can therefore be asked what the world will look like under commands that have not yet been executed.

The predictor comprises of two transformer blocks, each containing self-attention amongst queries, cross-attention to the memory and SwiGLU feedforward layers decide the requested horizon.
This attention does not use RoPE.
Output heads predict each agent's state $[x,y,v_x,v_y]$, its active probability and the number of evaders appearing between present and the requested future horizon.

The predictor is supervised against the true logged states, with arrival count, position and velocity trained via mean-squared error -- positions scaled by \qty{10}{\km} and velocities by \qty{1}{\km\per\s} -- and activity uses binary cross-entropy.
State and activity targets are provided for every interceptor and evader tracked by time $t$.
Evaders not yet observed have no known identity at $t$, so their future appearance is supervised in the predictor through the count target.

First, its losses train the observer to retain a belief from which past, present and future states can be recovered.
Second, its predictions at $k=0$ and $k=1$ provide anchors for the propagator when an agent's exact state is unavailable.
The propagator then learns a distribution around these anchors.

\subsubsection{Propagator}

The propagator generates the continuous states of two consecutive engagement frames using a flow matching on the straight-line (rectified) path \cite{Lipman2022,Liu2022}.
Let $z_1$ denote the standardized state-generation target: the residual to an anchor for agents whose states are known or believed, and the absolute state for agents not yet known.
The condition $c$ comprises the Observer's belief, anchors, knowledge flags, agent identities, defender commands, and sampled existence.
The task is to learn the conditional distribution $p_{\mathrm{data}}(z_1\mid c)$ of joint agent states.
The conditional generative model is a rectified flow: a probability transport from a Gaussian reference distribution to this data distribution.
From a belief built upon noisy measurements, the present frame is itself uncertain.
Athena must therefore sample a world consistent with what the defender has observed, then sample its successor.
In imagination, by contrast, the current state is already a sample from Athena and the task is to continue that particular world.

Each generation token carries identity, team, frame offset, a knowledge flag, an anchor state and, for interceptors, the applicable command and flight time.
The knowledge flag distinguishes three cases: \textit{exact}, \textit{believed} and \textit{unknown}.

\paragraph{Physics-based generative anchors}

For an agent with its current state known -- such as an interceptor or an evader in an imagined frame -- the anchor advances its state at its present velocity.
Namely, for position $p_t$ and velocity $v_t$,
\begin{align}
    \bar p_{t+k}=p_t+k\Delta t ~v_t,\qquad 
    \bar v_{t+k}=v_t,\qquad k\in\{0,1\}.
\end{align}
In the absence of a learned correction, Athena's physical prior assumes agents simply continue at their current velocity, with accelerations and other departures from this motion needing to be generated.

For an agent whose state is believed but not known exactly, such as a tracked evader, the anchor is the predictor's decoding at the requested horizon.
For unknown evader slots, no anchor is available.
The propagator must generate its absolute state, including the possibility that the slot becomes active for the first time.

Known and believed agents are represented by residuals to their anchors, gains doubled, having normalized position and velocity as above.
Unknown agents are represented by their normalized absolute states.
The distinction here aims to avoid repeatedly reconstructing a sampled agent from an uncertain belief, whilst leaving Athena free to generate agents for which no track exists.

\paragraph{Existence}

Before generating continuous motion, the propagator samples which agents exist in each of the two frames.
A separate three-block transformer conditions on the same tokens, anchors, commands and belief, and produces a Bernoulli probability for each agent slot and frame.
This head is trained via binary cross-entropy against the logged activity states.
Because appearances and endings are discrete, sometimes rare events, existence is generated separately.
Representing them only as continuous channels in a flow would make them difficult to sample reliably with a small number of integration steps.
Should existence be sampled, the generator produces states for the new active agents.
Training targets specify which agents are in each frame, but not why an agent disappeared or appeared, with those events needing to be represented through context.

\subsubsection{Conditional rectified flow}

The propagator learns the conditional distribution $p_{\mathrm{data}}(z_1\mid c)$ of joint agent states, where $z_1$ is the normalized state-generation target described above: a residual to an anchor for known or believed agents, or an absolute state for unknown agents.
The condition $c$ comprises the Observer's belief, agent identities, anchors, knowledge flags, defender commands and existence configuration.
The conditional generative model is constructed as a probability transport from a Gaussian reference distribution to this data distribution, namely a rectified flow \cite{Lipman2022,Liu2022}.

\paragraph{Probability transport}

Let $p_\tau(z\mid c)$ be a path of distributions indexed by pseudo-time $\tau\in[0,1]$, distinct from the engagement time $t$.
Let this path have endpoints
\begin{align}
    p_{\tau=0}(z\mid c)&=\mathcal N(z;0,I),\qquad p_{\tau=1}(z\mid c)=p_{\mathrm{data}}(z\mid c).
\end{align}
A velocity field $v(z,\tau,c)$ transports probability along this path if it satisfies the continuity equation,
\begin{align}
    \frac{\partial p_\tau}{\partial\tau}(z\mid c)
    +\nabla_z\cdot[p_\tau(z\mid c)v(z,\tau,c)]=0.
\end{align}
Equivalently, under the usual regularity conditions, particles evolving according to
\begin{align}
    \frac{dZ_\tau}{d\tau}
    =v(Z_\tau,\tau,c),
    \qquad Z_0\sim\mathcal N(0,I),
\end{align}
have distribution $p_\tau(\cdot\mid c)$.

\paragraph{Straight-line probability path}

A straight-line path is specified by independently pairing a data sample $z_1$ with Gaussian noise $z_0\sim\mathcal N(0,I)$ to form
\begin{align}
    z_\tau=(1-\tau)z_0+\tau z_1,
\end{align}
with constant velocity
\begin{align}
    \dot z_\tau=z_1-z_0.
\end{align}
For a fixed data endpoint, the intermediate distribution and a velocity that transports it are, for $\tau\in[0,1)$,
\begin{align}
    p_\tau(z\mid z_1)
    &=\mathcal N\left(z;\tau z_1,(1-\tau)^2I\right),\\
    u(z,\tau\mid z_1)
    &=\frac{z_1-z}{1-\tau}.
\end{align}
On a sampled path, the endpoint-conditioned velocity reduces to
\begin{align}
    u(z_\tau,\tau\mid z_1)
    &=\frac{z_1-[(1-\tau)z_0+\tau z_1]}{1-\tau}
    =z_1-z_0.
\end{align}
The full conditional probability path is the mixture
\begin{align}
    p_\tau(z\mid c)
    =\int p_\tau(z\mid z_1)\,
    p_{\mathrm{data}}(dz_1\mid c).
\end{align}
Each endpoint-conditioned distribution and its velocity satisfy the continuity equation.
Averaging their probability fluxes gives the marginal transport velocity
\begin{align}
    v^*(z,\tau,c)
    &=\frac{
        \int u(z,\tau\mid z_1)\,
        p_\tau(z\mid z_1)\,
        p_{\mathrm{data}}(dz_1\mid c)
    }{p_\tau(z\mid c)}\\
    &=\mathbb E[z_1-z_0\mid z_\tau=z,c].
\end{align}
This field satisfies the continuity equation for the mixture path.
Although individual endpoint-paired paths are straight, trajectories under the marginal field need not be: their velocities average over the possible agent states compatible with the belief and actions.

\paragraph{Conditional flow-matching objective}

Evaluating $v^*$ directly would require the unknown conditional data distribution.
Instead, a neural network is trained by regression on sampled endpoint pairs to approximate the velocity field.
Let $\mathcal P$ denote the empirical distribution of training pairs $(z_1,c)$.
Drawing a pair from $\mathcal P$, independent noise $z_0\sim\mathcal N(0,I)$ and $\tau\sim\mathcal U(0,1)$, the objective is
\begin{align}
    \mathscr L_{\mathrm{flow}}(\theta) =\frac{\mathbb E\left[\left\|\mathcal M_{\mathrm{act}}\odot\left(v_\theta(z_\tau,\tau,c)-(z_1-z_0)\right)\right\|_2^2\right]}{\mathbb E\left[d_{\mathrm{act}}\right]}.
\end{align}
where $\mathcal M_{\mathrm{act}}$ masks inactive agent coordinates and $d_{\mathrm{act}}$ is the number of active scalar coordinates.
The loss is thus evaluated on the continuous states of agents that exist in the target frames; their existence is learned separately.

\paragraph{Velocity network}

The velocity field $v_\theta$ is parameterized by a six-block transformer.
Each block combines self-attention over the 48 agent tokens of the two generated frames, cross-attention to the Observer's belief slots, and a SwiGLU feedforward layer.
Self-attention uses RoPE over the frame offset and anchor position, with spatial coordinates in units of \qty{4}{\km}.
Flow time $\tau$ enters only through a scaling of each branch, $(1+\gamma(\tau))$, with $\gamma$ initialized at zero.
The final velocity projection is also initialized at zero.

\paragraph{Generation}

A sample is drawn by integrating the learned transport ODE,
\begin{align}
    \frac{dz_\tau}{d\tau}
    =v_\theta(z_\tau,\tau,c),
    \qquad z_{\tau=0}\sim\mathcal N(0,I),
    \qquad \tau\in[0,1].
\end{align}
From $z^{(0)}=z_0$, generation integrates $N_\tau$ forward-Euler steps
\begin{align}
    z^{(n+1)}
    =z^{(n)}+\Delta\tau\,v_\theta(z^{(n)},n\Delta\tau,c),
    \qquad \Delta\tau=\tfrac{1}{N_\tau},
\end{align}
The number of integration steps used in each evaluation is specified in Section \ref{sec:experimental}.
The generated $z_1=z^{(N_\tau)}$ is transformed back to physical units, adding the corresponding anchor for known or believed agents.
Given the existence drawn beforehand, this gives the two generated engagement frames.

\subsection{Training}

Athena is trained in two stages on the logged engagements of Section \ref{sec:data}.
The first trains the observer and its predictor alone for 26,000 steps.
The predictor is queried at the seven horizons above, and supervised on state, activity and future-arrival count.
These losses force the predictive belief to retain information about hidden motion, past trajectories and the raid still to come.

The second stage jointly trains the observer and propagator for a further 10,000 steps.
Here, the propagator learns continuous states by flow matching and discrete existence by binary cross-entropy.
Gradients from the flow are stopped at the belief, so the observer continues to be trained through the predictor's objectives rather than backpropagation through the generative flow.

In 70\% of sampled engagements, frames from a randomly chosen step onward are replaced by their true complete states, imitating the form of frames fed back during imagination.
This teaches the observer to process both noisy measurements and complete agent states.
At inference time, the latter are generated, with errors carried into subsequent frames.

\subsection{Planning in Athena's imagination}
\label{sec:planning}

Having trained Athena as a dynamical world model, its imagined futures are used to make better decisions.
Every \qty{5}{\s}, the defender commits to a decision for the next \qty{5}{\s}: which interceptors to launch, and an aim point for each active interceptor.
A guidance law steers each interceptor towards its aim point.
Aim points are generated by the policy as offsets to a reference: the predicted intercept point of a track assigned to each interceptor.

A candidate plan is $a=(L,A,O)$ comprising a binary launch decision $L_i$, a track assignment $A_i$ and offset $O_i$ for each interceptor.
For an assigned track, its guidance point at step $s$ is
\begin{align}
    y_i(s)=r_i(s,A_i)+(\qty{20}{\km})O_i.
\end{align}
Here $r_i$ is the current predicted intercept point, and $O_i$ is dimensionless.
The offset is held in world coordinates relative to the moving reference during the commitment window.
Guidance turns the interceptor towards $y_i(s)$ subject to its turn-rate limit.
The assignment may also be \texttt{none}, in which case the reference point is $\qty{20}{\s}$ ahead along the current velocity of the interceptor.

Candidate decisions are proposed by a policy $\pi$ trained by proximal policy optimization (PPO) in the true simulator, acting on the defender's own states, tracker estimates, asset map and intent.
For each interceptor, the policy gives a Bernoulli launch probability $p_i$ and a categorical distribution $q_i$ over live evader tracks and \texttt{none}.
Decisions, held for $H=5$ steps, convert the per-step launch probability into a window-level probability 
\begin{align}
    p_i^H=1-(1-p_i)^H
\end{align}
for interceptors still in inventory.
The first candidate takes the mode of these probabilities, and each assignment distribution.
Subsequent candidates sample launches and assignments from them.
A launch means an attempt at launch during the commitment window.
Launches may be delayed, since the simulator permits no more than one launch per site per step.

For the offset search, candidates are perturbed from an initial mean,
\begin{align}
O_i=\mu_i(A_i)+\sigma_r\epsilon_i,
\quad \epsilon_i\sim\mathcal N(0,I_2).
\end{align}
With the assignment-only PPO policy, the initial mean is zero and the initial spread is $\sigma_0=0.5$ -- or \qty{10}{\km}  -- per coordinate.
If an assignment is retained from the preceding planning decision, its previous offset supplies the initial mean instead.
The first candidate uses the mean.

For each candidate, Athena samples full continuations of the engagement, holding its decision for the first $H$ steps and thereafter sampling the policy's actions in closed loop.
The continuation policy is stochastic, as in its training, rather than fixed to its most likely action.
When it retains an interceptor's assignment, it also retains the offset.
When the assignment changes, it uses the policy's offset, set to zero for the assignment-only policy.

To generate these futures, Athena first reads the real observation history into its predictive belief.
At a planning decision, this belief, its recurrent memory and the defender's tracker are copied for each imagined continuation.
The Propagator first samples a current joint state consistent with the measurements, together with its successor, and subsequently generates states conditioned on its own previous samples and the defender's commands.
Generated frames are read back by the observer.
Separately, the configured observation model produces noisy detections from the generated world, which update the copied tracker on which the continuation policy acts.
Thus, the policy sees only its simulated observations, while Athena generates the underlying states without using the simulator's transition dynamics.

Each continuation is imagined to the end of the engagement and scored against the asset map and launch price of Section \ref{sec:decision}.
Captures and leaks in imagination are recovered from generated trajectories and agent existence, not from event predictions.
The extractor classifies disappearances using capture and boundary tolerances of \qty{8}{\km}, distinct from the true simulator's event resolution, which determines the score when the selected controller is actually executed.

For a candidate $a$, let $\hat x^{(m)}_{t:T}(a)$ denote its $m$-th imagined continuation, and let $\mathscr{L}_{t:T}$ denote the score accrued from $t$ to the end of the engagement $-(\text{damage}+c_\mathrm{launch}\times\text{launches})$.
Damage and launches before $t$ are fixed and do not enter.
The estimated value of $a$ under the continuation policy $\pi$ is 
\begin{align}
    \hat Q^\pi(h_t,a)=\frac 1K\sum_{m=1}^K\mathscr{L}_{t:T}\left(\hat x^{(m)}_{t:T}(a)\right)
\end{align}
The dependence on the asset map and launch price -- fixed for the engagement -- is not explicitly notated.
Candidates are compared using common random numbers: for each imagined future, the random draws of the propagator, observation model and continuation policy are shared across candidates.

The candidate set is refined by cross-entropy search.
In the reported configuration, each of four rounds evaluates $C=32$ candidates, each with $K=16$ imagined futures.
After each round, the four candidates with the highest estimated scores determine empirical launch probabilities $\bar L_i$ and assignment frequencies $\bar A_{ij}$.
These are mixed with the original policy distribution
\begin{align}
    p_i^{(r+1)}=\alpha\bar L_i+(1-\alpha)p_i^H,\qquad
    q_{ij}^{(r+1)}=\alpha\bar A_{ij}+(1-\alpha)q_{ij}.
\end{align}
with $\alpha=0.7$.
For each new assignment, the new offset mean is the average amongst elite candidates sharing that assignment, or the policy mean if none do.
The offset spread is halved after each round, $\sigma_{r+1}=\tfrac12\sigma_r$.
The best candidate found so far is retained, unchanged, and remaining candidates are sampled from the refined distribution.
The search can thus construct decisions not proposed directly by the policy.

In total, four rounds of 32 candidates and 16 futures requires 2,048 imagined continuations per planning decision.
Four Euler steps are used in the propagator, trading some sampling accuracy for more candidates.
Random draws are shared across candidates within a round, but redrawn for subsequent rounds.
The planner retains the candidate with the highest estimated score across rounds, and commits its decision for the next \qty{5}{\s}.
The defender then receives new measurements and replans.
Performance is measured by executing the controller on held-out engagements in the true simulator.

Since Athena produces states and trajectories, rather than rewards, it never sees the asset map or launch price.
Each imagined future can therefore be scored against the particular objective of a commander.
The policy supplies candidate decisions; Athena supplies the estimate of what happens if they are taken.

\section{Baselines and reference methods}
\label{sec:baselines}

\begin{figure}[!h]
    \centering
    \includegraphics[width=\linewidth]{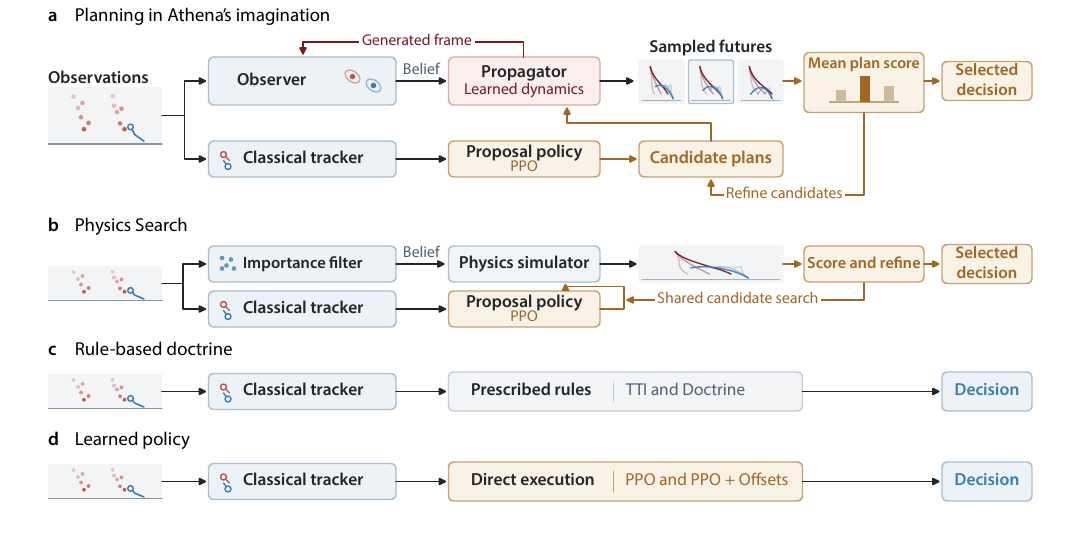}
    \caption{(a) Planning in Athena's imagination and (b) Physics Search share a proposal policy and candidate-search framework.
    (c) Rule-based doctrines and (d) reinforcement-learning policies act directly upon classical state estimates.}
    \label{fig:planning_architectures}
\end{figure}

Athena is evaluated against two classical estimators constructed with knowledge of the dynamics, observation law and scenario prior.
For control, the defender is played by handwritten doctrines, policies learned by reinforcement learning, and planners using the true dynamics in place of Athena.
References with privileged information examine the extent to which control is limited by partial observability.

Figure \ref{fig:planning_architectures} compares the baselines.
Athena and Physics Search share a candidate-search framework, differing in how the belief is constructed and how subsequent states are generated.
Rule-based doctrines and learned policies instead act directly upon classical state estimates, without sampling complete continuations at decision time.

\subsection{Classical state estimation}

The classical estimators aim to approximate the Bayesian belief $b_t^\star$ of the world given the history $h_t$.
Two sources of uncertainty are considered: the states of evaders detected at least once by time $t$, and the evaders not yet detected.
The latter need not be evaders still to appear, since an evader already in flight may have had each of its detections dropped.

\subsubsection{Kalman filtering and Bayesian arrivals (Kalman)}
\label{sec:kalman}

Since evaders travel at constant velocity, the state $\xi_t=[p_t^T,v_t^T]^T$ of a tracked evader can be estimated under a linear-Gaussian model,
\begin{align}
    \xi_{t+1}=F\xi_t,\qquad
    F=\begin{bmatrix} I_2 & \Delta t I_2 \\ 0 & I_2 \end{bmatrix},
    \qquad y_t=H_\mathrm{obs}\xi_t+\epsilon_t,\qquad
    H_\mathrm{obs}=\begin{bmatrix} I_2 & 0 \end{bmatrix},
    \qquad \epsilon_t\sim\mathcal N(0,R_t).
\end{align}
The prior over velocity is Gaussian, with moments matched to those of the scenario prior, and the process noise is zero.
The measurement covariance $R_t=\sigma_t^2I_2$ accounts for the two noise regimes of Table \ref{tab:params}.

Under these assumptions, the posterior is Gaussian,
\begin{align}
p(\xi_t\mid h_t)=\mathcal N(\xi_t;\mu_t,\Sigma_t),
\end{align}
with moments given by the Kalman filter \cite{Kalman1960}.
Propagation between measurements gives
\begin{align}
\mu_t^-&=F\mu_{t-1},\qquad
\Sigma_t^-=F\Sigma_{t-1}F^T,
\end{align}
and, upon receiving a detection,
\begin{align}
K_t&=\Sigma_t^-H_\mathrm{obs}^T(H\Sigma_t^-H_\mathrm{obs}^T+R_t)^{-1},\qquad
\mu_t=\mu_t^-+K_t(y_t-H_\mathrm{obs}\mu_t^-),\qquad
\Sigma_t=(I-K_tH_\mathrm{obs})\Sigma_t^-.
\end{align}
In the absence of a detection, the propagated moments are retained.
The implementation evaluates the equivalent Gaussian posterior along each spatial coordinate.
Existence, however, is determined heuristically: a tracked evader is considered active if its last detection is sufficiently recent and its estimated altitude remains positive.

\paragraph{Bayesian arrival model}

The tracker is supplemented by a Bayesian arrival model for evaders not yet detected, constructed from the scenario prior of Section \ref{sec:data}.
Let $m\in\{\text{empty},\text{wave},\text{ripple}\}$ denote the raid mode and $\mathcal D_t$ the first-detection times of evaders detected by time $t$.
The posterior over raid modes is
\begin{align}
P(m\mid\mathcal D_t)
=\frac{P(\mathcal D_t\mid m)P(m)}
{\sum_{m'}P(\mathcal D_t\mid m')P(m')}.
\end{align}
Appearances and first detections need not coincide.
Given an appearance at step $s$, and whilst the evader remains observable, its first-detection time $u$ has likelihood
\begin{align}
P(u\mid s)=(1-p_d)p_d^{u-s},
\qquad u\geq s,
\end{align}
where $p_d=0.05$ is the dropout probability.
Similarly, the probability of remaining undetected through step $t$ is $p_d^{t-s+1}$.

For ripple raids, the arrival model evaluates the count likelihood under the prior over the number and appearance times of evaders.
For wave raids, hypotheses over the number, sizes and timing of waves are enumerated, approximating the appearance time of each observed wave by its earliest detection.
Track positions are not used to refine appearance times.

Writing $\rho$ for a raid configuration, comprising the appearance times and initial states of its evaders, the conditional arrival distribution takes the form
\begin{align}
p(\rho\mid\mathcal D_t)
=\sum_m p(\rho\mid m,\mathcal D_t)P(m\mid\mathcal D_t).
\end{align}
Evaders sampled from this distribution may already be in flight, but not yet detected.
The tracker and arrival model are collectively referred to as \textit{Kalman}.

\subsubsection{Physics- and event-aware importance filtering (Importance Filter)}
\label{sec:importance}

The absence of an evader detection can arise from observation dropout, capture or leakage.
Moreover, the ending of an interceptor provides information about the evaders it may have encountered.
Such observations are not accounted for by independently filtering the motion of each evader.

The Importance Filter instead samples possible worlds, replaying them against the history of the engagement using the true dynamics.

\paragraph{Per-track importance sampling}

An evader's motion prior to capture or leakage is determined by its appearance time, entry position and velocity, collectively denoted $\eta_i$ for evader $i$.
Candidate trajectories $\eta_i^{(n)}$ are drawn from a proposal $q_i(\eta_i\mid h_t)$ informed by its position measurements and the scenario prior.
This combines a widened Gaussian approximation to the state posterior with components supported by the prior, with horizontal velocities restricted according to the scenario's boundary rule.

Under importance sampling \cite{Gordon1993}, the weight of a sample takes the form
\begin{align}
w_i^{(n)}
\propto
\frac{p(\eta_i^{(n)})
\ell_i(h_t\mid\eta_i^{(n)})}
{q_i(\eta_i^{(n)}\mid h_t)},
\end{align}
where $\ell_i$ denotes the per-track likelihood.
A preliminary replay against the recorded interceptor states favors trajectories consistent with detections, missed detections and observed interceptor endings.
A small positive preliminary weight is retained to preserve the support of the proposal.

For each tracked evader, 16,384 proposals are drawn over four candidate appearance steps.

\paragraph{Joint replay}

Since captures couple the existence of agents, the per-track samples cannot independently determine the state of the engagement.
Candidate joint worlds are assembled from the per-track samples, with unseen evaders drawn from the Bayesian arrival model above.

Let $\Phi_t(\rho,a_{<t})$ denote the replay of a sampled raid configuration $\rho$ to time $t$ under the recorded actions of the defender and the true dynamics, with the known initial interceptor configuration.
Each candidate world state is
\begin{align}
x_t^{(n)}=\Phi_t(\rho^{(n)},a_{<t}).
\end{align}
Joint importance weights account for consistency with observed interceptor activity, evader detections and missed detections, and correct for the preliminary resampling.
With normalized weights $\bar w^{(n)}$, the resulting belief is represented by the empirical distribution
\begin{align}
    b_t^{\mathrm{IF}}(dx) =\sum_{n=1}^{N_{\mathrm{joint}}}\bar w^{(n)}\delta_{x_t^{(n)}}(dx), \qquad \bar w^{(n)}=\frac{w^{(n)}}{\sum_jw^{(j)}},
\end{align}
where $\delta_x$ denotes a point mass at $x$.
The replay determines which evaders remain active, which have been captured and which have leaked.

The filter constructs $N_{\mathrm{joint}}=1024$ candidate joint worlds per estimation window.
It remains an approximation to the Bayesian belief $b_t^\star$: appearance-time priors are approximated independently amongst tracks before joint replay, and a fallback is required should no consistent joint world be sampled.
This estimator is referred to as the \textit{Importance Filter}.

\paragraph{Physics Search}

For planning, worlds sampled from $b_t^{\mathrm{IF}}$ are propagated using $P_\mathcal X$, with subsequent observations drawn from $P_\mathcal O$.
The candidate search of Section \ref{sec:planning} is retained, with the Importance Filter and true dynamics replacing Athena.
This controller is termed \textit{Physics Search}.

\subsection{Rule-based doctrines}

\subsubsection{Time-to-intercept (TTI)}

The time-to-intercept doctrine assigns interceptors to detected evaders by minimum-cost matching.
For interceptor $i$ and track $j$, the assignment cost is constructed from the predicted time to intercept $\hat T_{ij}$, with a penalty for intercepts occurring after the predicted ground arrival $\hat T_j^{\mathrm{ground}}$.

Given assignment costs $C_{ij}$, the matching minimizes
\begin{align}
    \sum_{i,j}C_{ij}A_{ij}, \quad A_{ij}\in\{0,1\},
\end{align}
over feasible matchings of interceptors and tracks, using the Hungarian method \cite{Kuhn1955}.
Variants request one or two interceptors per detected evader, subject to reachability, inventory and site-rate constraints.
Guidance steers each flying interceptor towards the predicted intercept point of its assigned track.
The asset map does not enter the assignment cost.

\subsubsection{Asset-aware doctrine (Doctrine)}

The asset-aware doctrine extrapolates each tracked evader to the ground and allocates interceptors according to the value of the ground it threatens.
For estimated position $\hat p_j$ and velocity $\hat v_j$ of a descending evader, the predicted time and location of impact are
\begin{align}
\hat T_j^{\mathrm{ground}}
&=-\frac{\hat p_{j,y}}{\hat v_{j,y}},\qquad
\hat x_j^{\mathrm{impact}}
=\hat p_{j,x}
+\hat T_j^{\mathrm{ground}}\hat v_{j,x}.
\end{align}
The threatened asset value is evaluated from $\mathscr V$ over a margin about $\hat x_j^{\mathrm{impact}}$, accounting for uncertainty in the predicted impact point.

Interceptors are requested for tracks threatening sufficiently valuable ground.
Flying interceptors are assigned by minimum-cost matching subject to reachability; should the requested coverage not be met, further interceptors are launched from sites that can reach the track in time.

The parameters are selected on 256 validation engagements at a launch price of 1.
The selected doctrine uses a margin of \qty{10}{\km} about the predicted impact point and requests one interceptor per high-value track.
This controller is referred to as \textit{Doctrine}.

\subsection{Reinforcement learning}

The learned controllers are trained by proximal policy optimization (PPO) \cite{Schulman2017}, with generalized advantage estimation \cite{Schulman2015}.
Let $s_t$ denote the input to the policy, comprising the defender's tracker estimates, its own interceptors, the asset map and the commander's intent.
For each interceptor, the policy parameterizes the distributions
\begin{align}
L_i&\sim\operatorname{Bernoulli}(p_i(s_t)),\qquad
A_i\sim\operatorname{Categorical}(q_i(s_t)),
\end{align}
over launch and assignment decisions, respectively.
Unavailable tracks are masked and launches are applicable only to interceptors in inventory.
Guidance converts assignments into turns as in Section \ref{sec:planning}.

\subsubsection{Policy optimization}

The reward $r_t$ is the negative damage and launch cost incurred at step $t$, scaled by 0.05 for optimization.
The return is undiscounted,
\begin{align}
G_t=\sum_{s=t}^{T-1}r_s.
\end{align}
A critic $V_\omega(s_t)$ estimates this return, from which the temporal-difference residual and generalized advantage estimate are constructed,
\begin{align}
\delta_t&=r_t+V_\omega(s_{t+1})-V_\omega(s_t),\\
\hat A_t&=\sum_{\ell=0}^{T-t-1}
\lambda_{\mathrm{GAE}}^\ell\delta_{t+\ell},
\end{align}
with $\lambda_{\mathrm{GAE}}=0.95$ and zero critic value at termination.

Writing $u_t$ for the sampled policy decision, the likelihood ratio under the updated policy $\pi_\varphi$ and the policy $\pi_{\varphi_{\mathrm{old}}}$ that collected the experience is
\begin{align}
    \rho_{\mathrm{PPO},t}(\varphi)=\frac{\pi_\varphi(u_t\mid s_t)}{\pi_{\varphi_{\mathrm{old}}}(u_t\mid s_t)}.
\end{align}
The clipped policy objective is
\begin{align}
\mathscr L_{\mathrm{PPO}}(\varphi)
=\mathbb E_t\left[
\min\left(
\rho_{\mathrm{PPO},t}(\varphi)\hat A_t,
\operatorname{clip}(\rho_{\mathrm{PPO},t}(\varphi),1-\varepsilon,1+\varepsilon)
\hat A_t
\right)
\right],
\end{align}
with $\varepsilon=0.2$, optimized alongside critic regression and a policy entropy bonus.

Each training iteration comprises 2,048 engagements, followed by four optimization epochs with minibatches of 16,384.
Adam is used with a learning rate of $3\times10^{-4}$.
The launch price is drawn log-uniformly on $[0.25,10]$ per training engagement, with evaluation at price 1 unless otherwise stated.
At inference, decisions are sampled from the policy as in training.

\subsubsection{Learning in the simulator (PPO)}

The policy collects its experience from complete engagements in the true simulator, whilst acting only upon the defender's observations.
This policy, termed \textit{PPO}, also supplies the proposal distribution for the search in Athena's imagination.

\subsubsection{Learning guidance offsets (PPO + Offsets)}

A second policy learns guidance offsets in addition to launches and assignments, parameterizing an assignment-conditioned Gaussian,
\begin{align}
O_i\sim\mathcal N\left(
\mu_i(s_t,A_i),\Sigma_i(s_t,A_i)
\right),
\end{align}
in the dimensionless units of Section \ref{sec:planning}.
This allows the policy to learn departures from nominal intercept guidance directly, rather than by search.

The policy is initialized from the simulator-trained assignment-only policy and trained for a further 1,000 iterations.
The Gaussian offset distribution is excluded from the entropy bonus, whilst the launch and assignment distributions retain theirs.
The resulting controller is termed \textit{PPO + Offsets}.

\subsection{Privileged-Information References}

\subsubsection{Perfect Tracks}

The current states of detected evaders are given exactly, rather than sampled from the Importance Filter.
Evaders not yet detected remain hidden and are sampled from the arrival model.
The difference between \textit{Perfect Tracks} and Physics Search measures the benefit of resolving uncertainty in the states of detected evaders, whilst retaining uncertainty about the unseen raid.

\subsubsection{Perfect-information oracle (Oracle)}
\label{sec:oracle}

The full world state $x_t$, including the raid yet to come, is supplied to the planner.
Its belief at decision time is therefore
\begin{align}
b_t^{\mathrm{oracle}}(dx)=\delta_{x_t}(dx).
\end{align}
The planner knows the number, appearance times and initial states of evaders before they are detected.
The \textit{Oracle} remains subject to the finite candidate search and is thus a reference with perfect information, rather than an exact optimum.

\subsection{Control Evaluation}

All controllers are evaluated in the true simulator on the held-out engagements and asset maps of Section \ref{sec:data}, with scores computed from the leaks and launches that occur during execution.

In the principal planning comparison, Athena evaluates sixteen futures per candidate, whilst Physics Search evaluates eight.
Search and policy-training budgets are stated alongside their respective results.

\section{Results}
\label{sec:results}

\subsection{Experimental Setup}
\label{sec:experimental}

Athena and the reference methods are evaluated on engagements drawn from the held-out test set of Section \ref{sec:data}.
Given the defender's history up to a conditioning time $t$, $K$ continuations are sampled.
Position error is evaluated with $K=8$ samples, whilst distributional accuracy and coverage use $K=16$, both with four Euler steps in the propagator.
The illustrated engagements comprise six of 32 sampled continuations generated under a common rollout policy and time limit.

\paragraph{Mean position error}

Physical fidelity is measured by how far the sampled positions of an agent lie from its true position at a given prediction horizon.
Let $\hat p^{(i,m)}_{t+k}$ denote the position of evader $i$ in the $m$-th imagined future and $p^{(i,\star)}_{t+k}$ its true position, at a horizon of $k$ steps.
The mean position error within an engagement is
\begin{align}
    \varepsilon_{\mathrm{pos}}(k)=\frac{1}{|\mathcal S_k|}\sum_{(i,m)\in\mathcal S_k}\left\|\hat p^{(i,m)}_{t+k}-p^{(i,\star)}_{t+k}\right\|_2,
\end{align}
where $\mathcal S_k$ comprises track--sample pairs for which the evader is tracked and active at $t$, and remains active in both the imagined and realized frames at $t+k$.
Errors are averaged equally over engagements containing eligible pairs.
This metric does not distinguish error in the learned dynamics from uncertainty in the state from which they propagate.
In autoregressive prediction, the imagined and recorded actions of the defender may also differ.

\paragraph{Distributional accuracy}

Athena generates a distribution rather than a single prediction, which should place probability near what actually happens without being more dispersed than the uncertainty warrants.
For a scalar quantity $y$, let $\{\hat y^{(m)}\}_{m=1}^M$ denote its sampled values and $y^\star$ its realized value, where $M$ is the number of samples in which the agent is active at the requested horizon.
The finite-ensemble estimate of the continuous ranked probability score (CRPS) is
\begin{align}
    \varepsilon_{\mathrm{CRPS}}=\frac{1}{M}\sum_{m=1}^M|\hat y^{(m)}-y^\star|-\frac{1}{2M(M-1)}\sum_{m,n=1}^M|\hat y^{(m)}-\hat y^{(n)}|.
\end{align}
The first term measures the distance of the samples from the truth, whilst the second accounts for their spread, without which the metric would favor a single prediction even where uncertainty exists.
The CRPS has the physical units of the predicted quantity, with lower scores indicating more accurate distributions.
It is evaluated separately along each spatial coordinate and averaged, at conditioning and one step thereafter.
For the Gaussian constant-velocity reference, the CRPS is evaluated analytically.

For integer-valued quantities, such as the number of evaders yet to appear, distributional accuracy is measured by the ranked probability score (RPS),
\begin{align}
    \varepsilon_{\mathrm{RPS}}=\sum_{n=0}^{N_{\max}}\left[\hat F(n)-F^\star(n)\right]^2,
\end{align}
where $\hat F(n)$ is the predicted probability of at most $n$ arrivals and $F^\star(n)$ the cumulative distribution concentrated at the realized count.
The score measures the accuracy of the distribution over arrival counts rather than that of its mean alone.
Arrival forecasts are evaluated over 512 conditioning histories, using 32 samples from Athena and 512 from the Bayesian arrival model per history.

\paragraph{Coverage}

If Athena assigns a probability of 90\% to an evader's position lying within an interval, the true position should fall within such intervals 90\% of the time.
Coverage is estimated from the rank of the realized position amongst the sampled positions.
For nominal coverage $1-\alpha$, the contribution of each prediction is the probability that its randomized rank lies within the central $1-\alpha$ fraction of the rank distribution, integrating over the rank interval to account for finite ensembles and ties.
Coverage is evaluated one step ahead and averaged over the two spatial coordinates.
Coverage below the nominal probability indicates intervals that are too narrow or misplaced, whilst coverage above it may indicate conservative predictions.
Coverage is evaluated alongside the CRPS, since broad intervals may contain the truth without providing precise predictions.

\paragraph{Control}

Controllers are evaluated by execution in the true simulator on 256 held-out engagements, each with a randomly drawn asset map.
Unless otherwise stated, the capture probability is $p_k=1$ and the launch price is 1.
Performance is measured by the score $J$ of Section \ref{sec:decision}, alongside the numbers of launches and leaks at the HVA.

Athena plans with 32 candidates, four rounds of refinement and 16 imagined futures per candidate, whilst Physics Search uses eight futures per candidate.
The privileged-information and model-mismatch comparisons are evaluated on subsets of 128 engagements.

Control comparisons are paired by engagement seed.
Uncertainties in control and physical-fidelity results denote one standard error over engagements or paired differences, as applicable.
Aggregate arrival forecasts are reported with 95\% confidence intervals obtained by bootstrapping over engagements.

\subsection{Physical fidelity under partial observability}

\begin{figure}[!h]
    \centering
    \includegraphics[width=\linewidth]{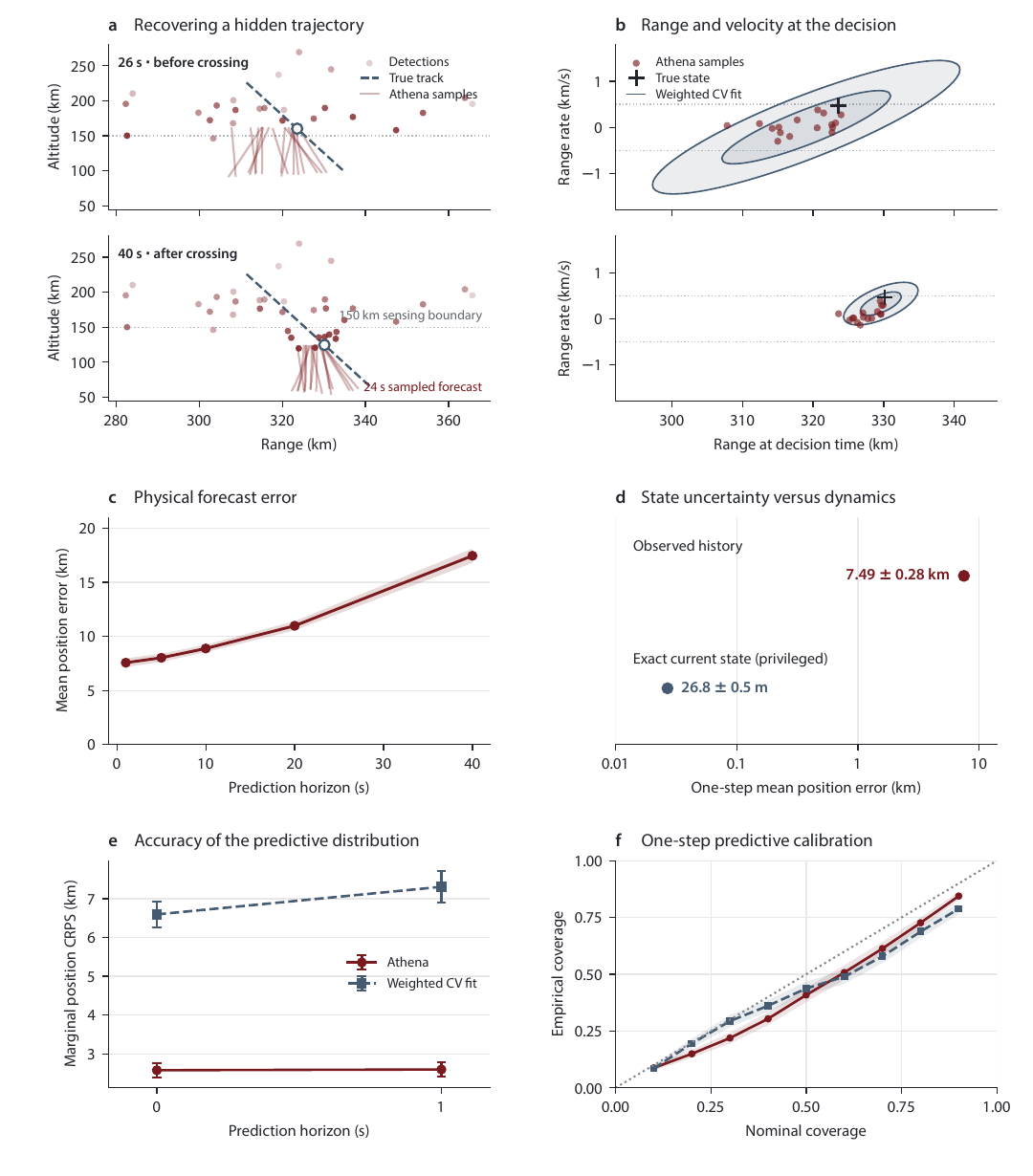}
    \caption{(a) Sampled trajectories conditioned on noisy position measurements.
    (b) Samples of the joint position--velocity distribution at the conditioning time, alongside the constant-velocity reference.
    (c) Mean sampled position error as a function of prediction horizon.
    (d) One-step position error with and without knowledge of the true current state.
    (e) Marginal position CRPS and (f) empirical coverage of one-step predictions.
    Reported uncertainties denote one standard error.}
    \label{fig:physical_fidelity}
\end{figure}

Figure \ref{fig:physical_fidelity}(a,b) illustrates the recovery of an evader's state from noisy position measurements.
Although its velocity is never measured, Athena must infer a distribution over it, since uncertainty in velocity carries into each subsequent frame.

The accuracy of the resulting distribution is examined in Figure \ref{fig:physical_fidelity}(e,f).
At a horizon of one step, Athena achieves a marginal position CRPS of approximately \qty{2.6}{\km}, compared with \qty{7.3}{\km} for the constant-velocity reference.
Both estimators exhibit some undercoverage, with realized states falling outside their predicted intervals more frequently than their nominal probabilities imply.

In autoregressive generation from the defender's history at $t=\qty{30}{\s}$, the mean position error grows from $\qty{7.56(41)}{\km}$ after one step to $\qty{17.45(66)}{\km}$ after \qty{40}{\s}.
Part of this error arises not from propagating the state, but from uncertainty in the state from which propagation begins.

The two are examined separately in Figure \ref{fig:physical_fidelity}(d), where the history and next commands are held fixed, but the propagator is additionally given the true current state.
The one-step position error falls from $\qty{7.49(28)}{\km}$ to $\qty{26.8(5)}{\m}$.
Given the current state, Athena's kinematic anchor and learned correction thus reproduce the local motion of evaders to an accuracy substantially below the resolution of the observations.

\subsection{Imagining the remainder of the engagement}

\begin{figure}[!h]
    \centering
    \includegraphics[width=\linewidth]{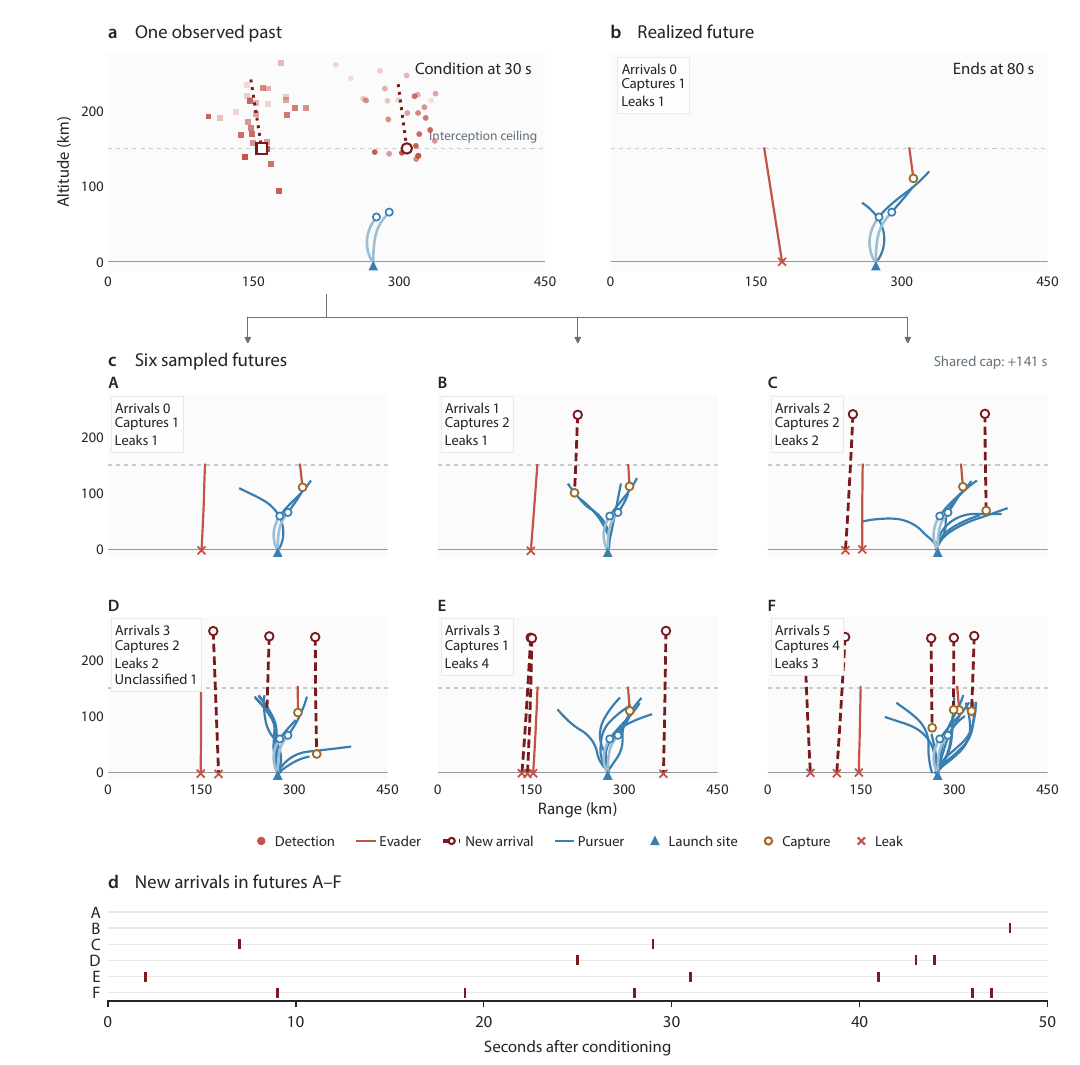}
    \caption{(a) The history available to Athena after \qty{30}{\s} of an engagement, with true trajectories overlaid for illustration.
    (b) Its realized continuation and (c) six of 32 continuations sampled from the same observed history under a common closed-loop policy.
    The commands may differ between samples as the policy acts upon their respective observations.
    Dashed evader trajectories denote follow-on arrivals.
    One disappearance in future D is classified as neither a capture nor a leak by the event extractor.
    (d) The appearance times of follow-on threats in the sampled continuations.}
    \label{fig:imagined_futures}
\end{figure}

The uncertainty in the remainder of an engagement extends beyond the motion of agents already observed.
Which evaders are captured, which reach the ground and how many more appear are all uncertain aspects of the remainder of an engagement.

Figure \ref{fig:imagined_futures} shows six continuations sampled from the same history at $t=\qty{30}{\s}$.
At this time, the defender has detected two evaders and launched two interceptors.
Whilst no further evaders appear in the realized engagement, Athena generates futures containing between zero and five further evaders amongst the samples shown.

Each future constitutes a joint realization of the engagement, rather than a collection of independently forecast trajectories.
New evaders appear, the defender acts upon its observations of the generated world, and captures and leaks are recovered from the resulting motion and existence of the agents.

\paragraph{Follow-on arrivals}

Unlike the future motion of a detected evader, the appearance of an additional evader cannot be inferred by extrapolating its measurements.
Athena must learn the distribution of the raid yet to come from the engagements on which it was trained.

Let $N_t(k)$ denote the number of evaders appearing between the conditioning time $t$ and horizon $t+k$.
Samples of $N_t(k)$ are recovered from the generated engagements and compared against the realized counts and the Bayesian arrival model of Section \ref{sec:kalman}.

The ranked probability score of Athena's arrival forecasts grows from approximately 0.18 at a horizon of \qty{5}{\s} to 0.71 at the end of the engagement, compared with 0.16 and 0.55, respectively, for the Bayesian arrival model.
The latter is supplied with the scenario prior, which Athena must instead infer from data.
Athena captures some of the uncertainty in the remaining size of the raid, although its forecasts of the unseen raid remain less accurate than those of the explicitly constructed arrival model.
Accurate prediction of the temporal clustering of follow-on waves has not yet been established.

\subsection{Planning in Athena's imagination}

\begin{figure}[h]
    \centering
    \includegraphics[width=\linewidth]{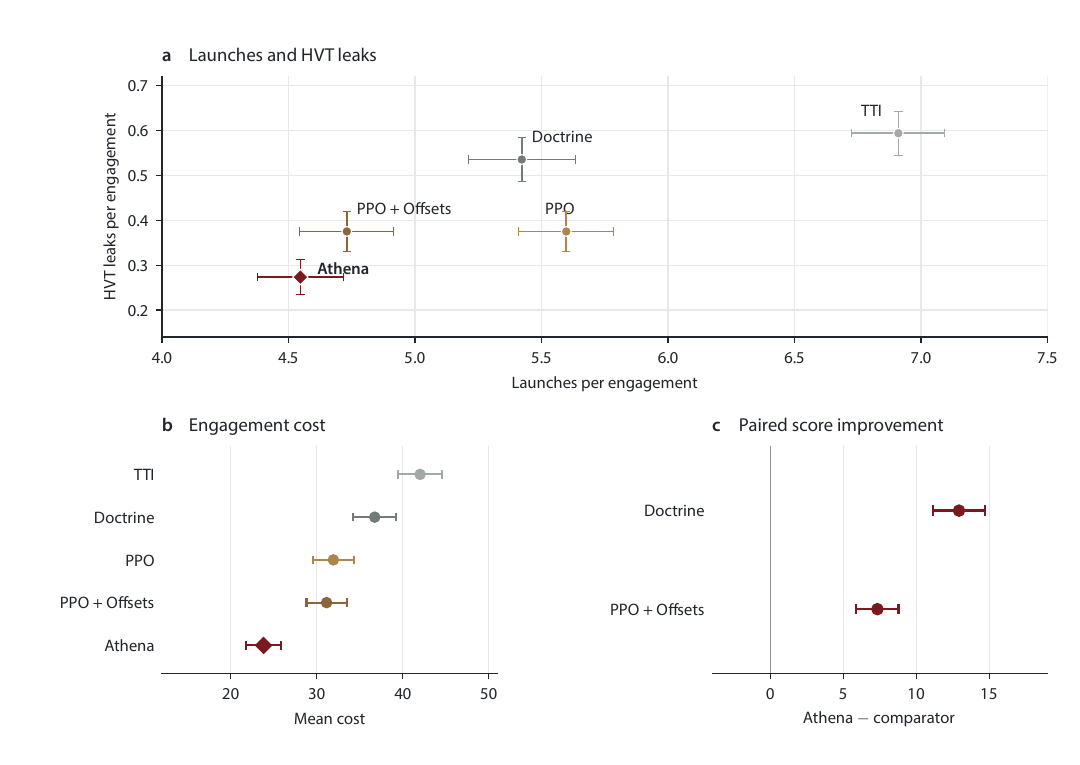}
    \caption{(a) Mean number of interceptor launches and HVA hits, (b) mean engagement cost $-J$, and (c) paired score improvements over Doctrine and PPO + Offsets.
    Results are obtained by executing each controller in the true simulator on 256 held-out engagements.
Error bars denote one standard error.}
    \label{fig:control_performance}
\end{figure}

Figure \ref{fig:control_performance} compares planning in Athena's imagination with the handwritten doctrines and learned controllers of Section \ref{sec:baselines}.
Relative to Doctrine, Athena reduces mean HVA hits from 0.535 to 0.273 per engagement, a reduction of 49\%, whilst reducing mean interceptor expenditure from 5.42 to 4.55, a reduction of 16\%.

Athena achieves a mean engagement score of $-23.80$, compared with $-36.73$ for Doctrine and $-31.14$ for PPO + Offsets.
The mean paired score improvements are $12.93\pm1.77$ and $7.33\pm1.45$, respectively, with corresponding 95\% confidence intervals of $[9.45,16.41]$ and $[4.48,10.18]$.
Athena incurs strictly lower engagement cost than PPO + Offsets in 65\% of engagements, and equal or lower cost in 81\%.

\paragraph{Beyond nominal guidance}

The search of Section \ref{sec:planning} affords the planner freedom beyond selecting which evader each interceptor engages, by allowing it to consider offsets from the nominal intercept point.

At the same candidate and rollout budget, introducing held offsets reduces the number of launches by $0.66\pm0.09$ per engagement and the asset damage cost by $1.68\pm1.11$, yielding a paired score improvement of $2.34\pm1.12$ over assignment-only search.
The corresponding change in the number of captures is $-0.06\pm0.06$.

Thus, part of the improvement afforded by planning arises from considering guidance decisions beyond those prescribed by the assignment-only policy.

\subsection{The value of information}

\begin{figure}
    \centering
    \includegraphics[width=\linewidth]{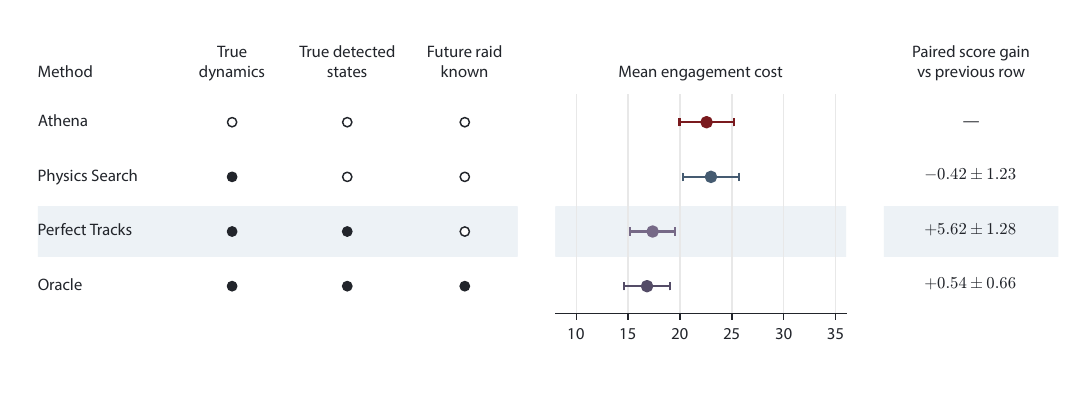}
    \caption{Filled circles indicate the dynamics or information supplied explicitly to each planner.
    Perfect Tracks is supplied with the exact states of detected evaders, whilst the Oracle additionally knows the raid yet to come.
    Costs and paired score differences are evaluated on a common subset of 128 held-out engagements.
    Uncertainties denote one standard error.}
    \label{fig:information_gap}
\end{figure}

The extent to which planning performance is limited by the learned model and partial observability is examined in Figure \ref{fig:information_gap}, through references afforded progressively more knowledge of the engagement.
Replacing Athena with the Importance Filter and the true dynamics gives a paired score difference of $-0.42\pm1.23$ over 128 common engagements, with a 95\% confidence interval of $[-2.85,2.01]$.
Giving the known-physics planner the exact states of detected evaders yields a further improvement of $5.62\pm1.28$, whilst knowledge of the raid yet to come yields an additional $0.54\pm0.66$.

Under the evaluated configurations, resolving uncertainty in the states of detected evaders affords a greater observed improvement than replacing the learned model with known dynamics and a classical estimator.
The comparison remains dependent upon the finite estimation and search budgets employed, which differ between Athena and Physics Search.

\subsection{Robustness}
\label{sec:pk}

The effect of a departure from the learned dynamics is examined by reducing the probability of capture to $p_k=0.7$, without retraining Athena or informing its planner of this change.

Over 128 held-out engagements, Athena achieves a mean score of $-29.13$, compared with $-36.76$ for PPO and $-38.82$ for Doctrine.
The paired improvement over Doctrine is $9.69\pm2.57$.

The advantage of planning in Athena's imagination therefore persists under this departure from the dynamics on which it was trained.

\subsection{Computational Cost}
\label{sec:compute}

The computational cost of planning is separated into that of estimating the current state and that of generating and scoring its possible continuations.
Athena updates its predictive belief as each frame arrives, with the recurrent state and finite attention cache of the Observer independent in size of the history length.
The planning implementation nevertheless retains and prepares the recorded history.
Physics Search instead reconstructs candidate world states through replay of the observed engagement, repeating the importance filtering at each round of search and sharing the sampled states amongst candidates within that round.

Both planners evaluate 32 candidates over four rounds of search.
Athena samples 16 continuations per candidate, whilst Physics Search samples eight, amounting to 2,048 and 1,024 candidate--continuation evaluations per planning decision, respectively.

\paragraph{Training and model size}

Athena comprises 27.4 million trainable parameters, excluding the proposal policy.
The Observer checkpoint used for initialization was trained for 26,000 updates in 2.43 hours on a shared NVIDIA B200, whilst joint training of the world model required a further 10,000 updates in 0.64 hours on an NVIDIA H200.
The two stages account for approximately 3.07 GPU-hours of recorded training time.

\paragraph{Generation cost}

On a single NVIDIA H200, Athena generates a batch of 128 continuations, eight for each of 16 engagements, in \qty{8.99}{\s}.
Generation begins at simulated time zero from an initialized belief and proceeds until termination or the \qty{171}{\s} simulation limit, using four Euler steps per transition.
The measurement includes rollout under a fixed policy and outcome extraction, but does not represent the end-to-end cost of a planning decision.
The \qty{5}{\s} replanning interval is expressed in simulated rather than wall-clock time.

\section{Discussion}

\paragraph{Physics and learning}

Physics Search requires an explicit construction of the defender's belief from the governing dynamics, observation law and scenario prior.
Athena, rather, learns its predictive belief from logged engagements, achieving comparable observed planning performance in the setting considered.
The use of kinematic anchors reflects the distinction between what is already known of the physical world and what must be learned.
Rather than relearning elementary kinematics, Athena learns distributions over departures from nominal motion, alongside uncertainty in the underlying states and existence of agents.
The relative merits of learned and explicitly constructed models will depend upon the availability of data, the fidelity of the prescribed physics and the computational cost of inference.

\paragraph{Separating the world from the objective}

Since neither the asset map nor its valuation enters the world model, the same generated engagement can be evaluated under different objectives without retraining Athena.

\paragraph{Limitations}

The engagement considered is two-dimensional, with non-reactive evaders, labeled detections and a prescribed distribution of arrivals.
Training relies upon complete state histories alongside the defender's observations.
Athena's predictive distributions exhibit undercoverage, and its forecasts of follow-on threats remain less accurate than those of the Bayesian arrival model.
The model-mismatch experiment considers only a change in capture probability, leaving broader generalization beyond the training distribution unexamined.

\subsection{Future Work}

\paragraph{Learning from observational data}

The present engagements are generated by a simulator whose dynamics and observation law are known.
However, learning from observational data introduces a further difficulty: the true states used to supervise Athena may be unavailable.
An open question is whether a predictive belief and generative model can be learned directly from incomplete and asynchronous observations.

\paragraph{Generalization}

The extent to which Athena generalizes beyond the dynamics, observation laws and arrival distributions encountered during training was not tested.
Further work should also examine the extent to which a world model trained independently of the objective can be reused across different objectives.

\section{Conclusion}

This work introduced Athena, a generative world model that learns the evolution of partially observed multi-agent engagements from logged data.
A predictive belief and conditional generative propagator represent uncertainty in the states of detected agents, their subsequent motion and the appearance of agents yet to be observed.
The principal findings are as follows:

\begin{itemize}
    \item \textbf{Predictive fidelity.} Athena reduces the one-step marginal position CRPS by approximately 64\% relative to the constant-velocity reference, from \qty{7.3}{\km} to \qty{2.6}{\km}.
    \item \textbf{Planning in imagination.} Across 256 held-out synthetic engagements, Athena reduces mean engagement cost by 35.2\% relative to Doctrine and by 23.5\% relative to PPO + Offsets.
    High-value asset hits are reduced by 49\% and 27\%, respectively, whilst interceptor expenditure is reduced by 16\% and 4\%.
    Athena incurs no higher an engagement cost than PPO + Offsets in 81\% of engagements.
    \item \textbf{The value of information.} No statistically significant improvement is observed upon replacing Athena with known dynamics -- which is privileged -- and classical state estimation over 128 common engagements.
    Providing the known-physics planner with the exact states of detected evaders reduces its mean engagement cost by approximately 24\%.

    \item \textbf{Computational cost.}
    Batched generation on an NVIDIA H200 achieves a throughput of 14.2 complete engagement continuations per second, corresponding to an amortized generation time of approximately \qty{70}{\ms} per continuation.
    On this GPU, that corresponds to almost 5,000 simulator seconds per wall-clock second.
\end{itemize}

By learning the physical evolution of the engagement independently of its objective, Athena separates the representation of the world from the valuation of its outcomes.
\bibliography{sample}

\end{document}